\documentclass[discussion]{clv2025}

\jvol{vv}
\jnum{nn}
\jyear{2026}

\dochead{Squibs and Discussions}

\usepackage[british]{babel}
\usepackage{microtype}
\usepackage{amsmath}
\usepackage{booktabs}
\usepackage{siunitx}
\hypersetup{hidelinks}

\makeatletter
\let\clv@appendix\appendix
\renewcommand\appendix{\clv@appendix\renewcommand\thesection{\Alph{section}}}
\renewcommand{\appendixsection}[1]{\refstepcounter{section}%
  \setcounter{table}{0}\setcounter{figure}{0}\setcounter{equation}{0}%
  \section*{Appendix \thesection: #1}}
\makeatother

\runningtitle{Words or Contexts?}
\runningauthor{Shafiabadi and Wisniewski}

\newcommand{\cell}[2]{\ensuremath{#1}S\,\ensuremath{#2}A}
\newcommand{\DU}{\cell{\searrow}{\nearrow}}
\newcommand{\UU}{\cell{\nearrow}{\nearrow}}
\newcommand{\DD}{\cell{\searrow}{\searrow}}
\newcommand{\UD}{\cell{\nearrow}{\searrow}}
\newcommand{\Spos}{\ensuremath{S^{+}}}
\newcommand{\Sneg}{\ensuremath{S^{-}}}

\newcommand{\ResNWords}{9{,}078}
\newcommand{\ResPubDownUp}{91.5}

\newcommand{\ResConfoundNContexts}{3{,}087}
\newcommand{\ResConfoundNegativeRate}{100}
\newcommand{\ResConfoundPositiveLeakRate}{8.8}
\newcommand{\ResRotationDShare}{98.7}
\newcommand{\ResRotationMUpShare}{46.9}
\newcommand{\ResRotationMDownShare}{53.1}

\newcommand{\ResRelMedianN}{3}
\newcommand{\ResRelSlopeMedian}{0.14}
\newcommand{\ResRelFinalMedian}{0.40}
\newcommand{\ResRelSlopeBelowHalf}{88.2}

\newcommand{\ResRelFinalBelowHalf}{60.0}
\newcommand{\ResStabilityNWords}{86}
\newcommand{\ResStabilityNSplits}{200}
\newcommand{\ResStabilityMinContexts}{8}
\newcommand{\ResStabilityRawSA}{0.995}
\newcommand{\ResStabilityPiSA}{\ensuremath{-0.002}}
\newcommand{\ResStabilityRawMD}{0.626}
\newcommand{\ResStabilityPiMD}{0.25}

\newcommand{\ResIccSPosSlope}{0.05}
\newcommand{\ResIccSPosFinal}{0.18}

\newcommand{\ResIccMSlope}{0.03}

\newcommand{\ResIccDSlope}{0.04}
\newcommand{\ResIccDFinal}{0.06}

\newcommand{\ResIccNWords}{90}
\newcommand{\ResIccNContexts}{3{,}087}

\newcommand{\ResNCheckpoints}{29}
\newcommand{\ResMinContextLen}{8}
\newcommand{\ResMaxContexts}{50}
\newcommand{\ResPubMaxContexts}{512}
\newcommand{\ResIccNOutsideBank}{5}
\newcommand{\ResIccBandWordsLow}{30}
\newcommand{\ResIccBandCtxLow}{486}

\newcommand{\ResIccBandCtxMid}{1{,}101}

\newcommand{\ResIccBandCtxHigh}{1{,}500}
\newcommand{\ResIccNZero}{34.2}
\newcommand{\ResIccNwMin}{5}
\newcommand{\ResIccNwMedian}{37.5}
\newcommand{\ResIccNwMax}{50}
\newcommand{\ResIccDfBetween}{89}
\newcommand{\ResIccDfWithin}{2{,}997}
\newcommand{\ResIccSPosSlopeCI}{[0.03, 0.07]}
\newcommand{\ResIccSPosSlopeCIF}{[0.03, 0.08]}

\newcommand{\ResIccSPosSlopeF}{2.89}
\newcommand{\ResIccSPosSlopeP}{\ensuremath{3 \times 10^{-17}}}
\newcommand{\ResIccSPosSlopeBandLow}{0.06}

\newcommand{\ResIccSPosSlopeBandMid}{0.08}

\newcommand{\ResIccSPosSlopeBandHigh}{0.02}

\newcommand{\ResIccSPosFinalCI}{[0.11, 0.24]}
\newcommand{\ResIccSPosFinalCIF}{[0.14, 0.24]}

\newcommand{\ResIccSPosFinalF}{8.66}
\newcommand{\ResIccSPosFinalP}{\ensuremath{8 \times 10^{-95}}}
\newcommand{\ResIccSPosFinalBandLow}{0.08}

\newcommand{\ResIccSPosFinalBandMid}{0.11}

\newcommand{\ResIccSPosFinalBandHigh}{0.25}

\newcommand{\ResPhaseZeroIccRange}{0.03--0.18}

\newcommand{\ResHZeroRho}{0.026}
\newcommand{\ResHZeroCellRange}{24.6--25.4}
\newcommand{\ResMinShareNOne}{21.3}
\newcommand{\ResMinShareNTwoFour}{7.5}
\newcommand{\ResMinShareNFivePlus}{0.7}
\newcommand{\ResMinShareNFiftyPlus}{0.0}
\newcommand{\ResMinUnderFive}{96.6}
\newcommand{\ResFloorPooledMinority}{8.5}
\newcommand{\ResFloorShareNOne}{26.5}

\newcommand{\ResHalfMajority}{99.75}

\newcommand{\ResGAnomalyN}{224}

\newcommand{\ResGAnomalyGap}{9}
\newcommand{\ResDrawsCorrSNegRange}{0.16--0.17}
\newcommand{\ResDrawsAllThreeExpectedN}{7.7}
\newcommand{\ResDrawsChiSqN}{199}
\newcommand{\ResDrawsChiSqNdf}{8}
\newcommand{\ResDrawsRhoN}{0.09}
\newcommand{\ResRedrawsOverlapRatioNRange}{1.5--1.9}

\newcommand{\ResAxisSignFlipMax}{1.4}
\newcommand{\ResAxisCatChange}{2.5}
\newcommand{\ResAxisMinorityKept}{97.8}
\newcommand{\ResAxisIccSlopeSteps}{0.05}
\newcommand{\ResAxisCorrMin}{\ensuremath{-0.20}}
\newcommand{\ResAxisCorrMax}{0.22}
\newcommand{\ResAxisOverlapRatioNRange}{1.5--1.7}
\newcommand{\ResCtxSameArticleShare}{18}
\newcommand{\ResIccSlopeArticle}{0.03}
\newcommand{\ResIccFinalArticle}{0.15}
\newcommand{\ResSBEmpiricalExample}{0.18 against 0.23 for five contexts}

\newcommand{\ResRedrawsNWords}{9{,}078}
\newcommand{\ResRedrawsRateRange}{6.0--6.2}

\newcommand{\ResRedrawsOverlapShareRange}{16.7--21.5}

\newcommand{\ResRedrawsAllThreeObserved}{29}

\newcommand{\ResFicarraIccCtxFinalRange}{0.16--0.23}

\newcommand{\ResFicarraNSeeds}{3}
\newcommand{\ResFicarraNContextsPerWord}{100}
\newcommand{\ResFicarraRelMin}{0.95}

\newcommand{\ResChangBergenIccCtxFinalLSTM}{0.40}
\newcommand{\ResChangBergenIccCtxFinalGPT}{0.28}
\newcommand{\ResChangBergenIccCtxFinalBiLSTM}{0.33}
\newcommand{\ResChangBergenIccCtxFinalBERT}{0.31}
\newcommand{\ResChangBergenIccCtxFinalRange}{0.28--0.40}

\newcommand{\ResWvcCorrMW}{0.05}
\newcommand{\ResWvcCorrMWCI}{[0.03, 0.08]}

\newcommand{\ResWvcCellRepoA}{0.05 [0.03, 0.08]}
\newcommand{\ResWvcCellRepoB}{0.01 [\ensuremath{-0.01}, 0.03]}

\newcommand{\ResWvcCellSampA}{0.21 [0.04, 0.40]}
\newcommand{\ResWvcCellSampB}{0.03 [\ensuremath{-0.13}, 0.19]}
\newcommand{\ResWvcCorrMWRange}{0.01--0.23}

\newcommand{\ResWvcCorrSNegW}{0.04}
\newcommand{\ResWvcDDCtxShare}{99}
\newcommand{\ResWvcDDWShare}{1}

\newcommand{\ResWvcBaselineAgree}{0.18}
\newcommand{\ResWvcSplitHalf}{0.68}
\newcommand{\ResWvcNPositions}{388{,}461}
\newcommand{\ResWvcCorrSPosW}{0.04}
\newcommand{\ResWvcCorrSPosWCI}{[0.01, 0.06]}

\newcommand{\ResWvcCorrSPosWMin}{\ensuremath{-0.18}}
\newcommand{\ResWvcCorrSPosWMax}{0.19}
\newcommand{\ResWvcCorrFinalSPosW}{0.31}
\newcommand{\ResWvcCorrFinalSPosWSample}{0.49}
\newcommand{\ResWvcCellSPosRepoA}{0.04 [0.01, 0.06]}
\newcommand{\ResWvcCellSPosRepoB}{\ensuremath{-0.02} [\ensuremath{-0.04}, 0.00]}

\newcommand{\ResWvcCellSPosSampA}{\ensuremath{-0.07} [\ensuremath{-0.32}, 0.22]}
\newcommand{\ResWvcCellSPosSampB}{\ensuremath{-0.18} [\ensuremath{-0.36}, 0.02]}
\newcommand{\ResWvcIccPmiPosSlope}{0.07}
\newcommand{\ResWvcIccPmiPosFinal}{0.15}
\newcommand{\ResWvcIccPmiNegSlope}{0.02}
\newcommand{\ResWvcIccPmiNegFinal}{0.05}
\newcommand{\ResWvcIccSNegSlope}{0.03}
\newcommand{\ResWvcIccSNegFinal}{0.08}
\newcommand{\ResWvcIccPmiPosSlopeB}{0.71}
\newcommand{\ResWvcIccPmiPosFinalB}{0.65}
\newcommand{\ResWvcBiasMedianFinal}{0.39}
\newcommand{\ResWvcBiasSlopeVarShare}{41}

\newcommand{\ResWvcCorrSPosWFull}{0.17}
\newcommand{\ResWvcCorrSPosWFullCI}{[0.15, 0.20]}
\newcommand{\ResWvcIccPmiFullSlope}{0.06}
\newcommand{\ResWvcIccPmiFullFinal}{0.15}
\newcommand{\ResWvcSplitHalfFull}{0.61}
\newcommand{\ResWvcDisattOff}{\ensuremath{-0.13}}
\newcommand{\ResWvcDisattOffCI}{[\ensuremath{-0.60}, 0.41]}
\newcommand{\ResWvcDisattFull}{0.35}
\newcommand{\ResWvcDisattFullCI}{[\ensuremath{-0.06}, 0.74]}
\newcommand{\ResWvcDisattEmpty}{\ensuremath{-0.32}}
\newcommand{\ResWvcDisattEmptyCI}{[\ensuremath{-0.64}, 0.04]}
\newcommand{\ResWvcDisattValidUpper}{0.41}
\newcommand{\ResWvcRelSPos}{0.31}
\newcommand{\ResWvcRelWOff}{0.92}

\newcommand{\ResWvcRsqMax}{3.4}
\newcommand{\ResWvcVarRatioCorpusBank}{0.07}
\newcommand{\ResWvcVarRatioCorpusSampleMax}{0.32}
\newcommand{\ResWvcVarRatioEmptyBank}{2.4}
\newcommand{\ResWvcCorrWPmiEmptyBank}{0.84}
\newcommand{\ResDisattMOff}{0.40}
\newcommand{\ResDisattMOffCI}{[0.07, 0.75]}
\newcommand{\ResDisattMEmpty}{0.06}
\newcommand{\ResDisattMEmptyCI}{[\ensuremath{-0.23}, 0.34]}
\newcommand{\ResWvcCellSPosRepoFull}{0.17 [0.15, 0.20]}
\newcommand{\ResWvcCellRepoFull}{0.13 [0.11, 0.15]}
\newcommand{\ResWvcCellSPosSampFull}{0.19 [\ensuremath{-0.03}, 0.40]}
\newcommand{\ResWvcCellSampFull}{0.23 [0.00, 0.44]}
\newcommand{\ResWvcCorrMWFull}{0.13}
\newcommand{\ResWvcCorrFinalSPosWFull}{0.40}
\newcommand{\ResWvcCorrFinalSPosWFullSample}{0.54}
\newcommand{\ResWvcBaselineAgreeFull}{0.18}
\newcommand{\ResWvcCorpusAgree}{0.80}
\newcommand{\ResWvcCorrSNegWFull}{0.03}
\newcommand{\ResWvcDDCtxShareFull}{97}
\newcommand{\ResWvcDDWShareFull}{1}
\newcommand{\ResWvcIccPmiNegSlopeFull}{0.03}
\newcommand{\ResWvcIccPmiNegFinalFull}{0.06}

\newcommand{\ResWvcOwnShareMedianFinal}{87}

\begin{document}

\title{Words or Contexts? What Word-Level Labels Built from Surprisal
Trajectories Measure}

\author{Nazanin Shafiabadi$^{1}$ and Guillaume Wisniewski$^{2}$}

\affilblock{
    \affil{Sorbonne Université, ISIR, 75005 Paris, France\\\quad \email{nazanin.shafiabadi@isir.upmc.fr}}
    \affil{Université Paris Cité, LLF, CNRS, 75013 Paris, France\\\quad \email{guillaume.wisniewski@u-pariscite.fr}}
}

\maketitle

\begin{abstract}
Studies of how language models learn words often follow the surprisal of
individual words across training and summarise each trajectory by a
slope, a final level or a category. We show that such summaries often
reflect the contexts sampled for a word more than the word itself. Most words are rare, so their means rest on few contexts and separate words
poorly; once surprisal is split into a word-specific and a context-specific
term, its measured trend owes little to the first; and in a published set of word categories, nearly all the words placed in
atypical categories rest on fewer than five contexts, and they change when
the mask positions are drawn again. We recommend
reporting, before interpreting differences between words, the
between-word reliability of a summary, its word-specific and
context-specific terms separately and, for categorical labels, their
agreement across independent draws of contexts.
\end{abstract}

\section{Introduction}
\label{sec:intro}

How a language model comes to know a word, and whether some words are
learned earlier, more reliably or differently from others, is now
routinely studied by tracking the surprisal of that word, its
negative log-probability under the model in context, across the
checkpoints saved during the model's training
\citep{liu-etal-2021-probing-across}. Such trajectories, or scalar summaries derived from them, are used to
assign word-level labels: an age of acquisition
\citep{chang-bergen-2022-word,portelance-etal-2023-predicting}, per-token
measures of final surprisal \citep{chang-etal-2024-characterizing},
distributional signatures of word learning
\citep{ficarra-etal-2025-distributional}, a learning stage compared with
those of children
\citep{evanson-etal-2023-language}, or a categorical trend label
\citep{shafiabadi-wisniewski-2025-beyond}.

Two difficulties motivate revisiting such measurements. First, most of
these studies, like \citet{chang-bergen-2022-word}, fix a word bank
(the set of words to be labelled) and then extract its contexts from an
evaluation corpus, as we could check for the three whose data are released
(Section~\ref{sec:reliability} and Appendix~\ref{app:replication}). Unless the bank is restricted to
well-attested words, the number of contexts per word then follows the
Zipfian distribution of the corpus: \ResFloorShareNOne\% of the
\ResNWords~words of \citet{shafiabadi-wisniewski-2025-beyond}, the
testbed of our analyses, have a single context, so that any statistic
computed for them rests on one observation. Second, a surprisal
trajectory conflates what a model has learned about a word with what it
has learned about the contexts sampled for it: falling surprisal can
reflect a better model of the word, a better model of its contexts, or
both, and the trajectories used in existing work do not distinguish
these.

These difficulties bear directly on the studies cited above: to our
knowledge, most of them read word-level labels off trajectories without
quantifying how much of what they report is due to either. We measure the
impact of each on a testbed, the categories of
\citet{shafiabadi-wisniewski-2025-beyond}. For the first difficulty, the few contexts behind most word means, we measure the
between-word reliability of a summary, which is high only if its variance
between words is large relative to its variance across the contexts of a
single word (Section~\ref{sec:reliability}). For the second, the conflation of word and context, we use an
exact decomposition of the surprisal of a word in a context into a term
that depends on the word alone, its negative log-probability irrespective
of context, minus one that depends on the context, the pointwise mutual
information between word and context (Section~\ref{sec:setup}), and
estimate which of the two the differences between words follow
(Section~\ref{sec:terms}). We then apply both analyses to the testbed's
categories, which contrast two surprisals of the same word
(Sections~\ref{sec:rotation} and~\ref{sec:mechanism}). The results call
for three reporting practices, which we set out in
Section~\ref{sec:discussion}.

\section{Setup}
\label{sec:setup}

\subsection{Word-level surprisal trajectories}
The surprisal of a word $w$ in a context~$c$ (an occurrence of $w$ in an
evaluation corpus with the text around it) is the negative log-probability
that a language model assigns to $w$ there, $-\log_2 p(w \mid c)$---the context being
the preceding words for an autoregressive model or the surrounding words for a masked one, which predicts $w$ hidden behind a mask token. Averaged over a
corpus, it gives the loss curve of the model, which is silent on any
single word; the studies cited in the Introduction therefore follow the
curve of each word, $t \mapsto \bar{S}_t(w)$---the mean surprisal of $w$
over a sample of contexts at checkpoint~$t$---and summarise that curve by
a scalar. The labels cited in the Introduction all rest on one of two
kinds of summary: one of the dynamics of the curve (an age of
acquisition, the step at which a sigmoid fitted to the curve gets halfway
from chance to the word's lowest surprisal; a learning stage; a trend
label) and one of the level it reaches (a final surprisal). We use one
summary of each kind throughout: the least-squares slope of the curve
against the checkpoint index,\footnote{As in the testbed; fitting against training steps instead
changes the sign of at most \ResAxisSignFlipMax\% of slopes and the
category of \ResAxisCatChange\% of words, and none of our conclusions
(Appendix~\ref{app:axis}).} and its final level (its value at the last
checkpoint). Such a curve, and any summary of it, is an average over the
few contexts in which the word happens to occur (the first difficulty),
and it mixes the progress of the model on the word with its progress on
those contexts (the second).

The second difficulty can be stated exactly. Let $p_t(w)$ be the
probability that the model at checkpoint $t$ assigns to $w$ irrespective
of context, a baseline that no model outputs directly and that
Section~\ref{sec:terms} estimates, and $\mathrm{PMI}_t(w, c) = \log_2\bigl(p_t(w \mid c) /
p_t(w)\bigr)$ the gain in log-probability that a context~$c$ brings to
$w$ over that baseline: how much more, or less, predictable $w$ becomes
once $c$ is taken into account. By definition of PMI,
\begin{equation}
  -\log_2 p_t(w \mid c) = -\log_2 p_t(w) - \mathrm{PMI}_t(w, c),
  \label{eq:decomposition}
\end{equation}
so the surprisal of $w$ is a word-specific term, constant across the
contexts of $w$ at a given checkpoint (word-specific in this sense only),
minus a context-specific one, which varies with the context but depends
on the word too. This decomposition of surprisal into unigram surprisal
and pointwise mutual information is not new: reading-time studies use it
to separate the effect of frequency from that of context
\citep{opedal-etal-2024-role}, and argue that both parts should come from
the same model \citep{hopton-etal-2026-revisiting}. To our knowledge,
it has not been used to reinterpret the word-learning results drawn from
surprisal trajectories.\footnote{\citet{chang-etal-2024-characterizing}
do, however, compare these trajectories with unigram surprisal.} A
falling surprisal can thus reflect a model that has come to give the word
more probability irrespective of context (the first term), one that has
come to use context better (the second), or both, and a mean surprisal
curve does not tell them apart. Unlike a corpus frequency, the first term
is a property of the model and moves with the checkpoint. How much each
term contributes to the trend of a curve is thus an empirical question,
which Section~\ref{sec:terms} puts to the data.

\subsection{Testbed and data}
We take as testbed the study of \citet{shafiabadi-wisniewski-2025-beyond},
which releases not only its final results but also the word-level material
our analyses use: a word bank of \ResNWords~words, a file of their
per-word mean trajectories (the released file), which, as we found, comes from another run of the same code as the
published figures,\footnote{The two runs share their code, checkpoints and
contexts, but for \ResGAnomalyN{} words with at least five contexts the
released file gives an anti-surprisal about \ResGAnomalyGap~bits lower at
the last checkpoint than the published run does, a gap that no new draw of
mask positions reproduces. We therefore take every result of the testbed
from the published run, which is available with our data.} and its scoring code, which it applies to
\ResNCheckpoints~checkpoints of the first MultiBERTs seed
\citep{sellam-etal-2022-multiberts}, a BERT model released with its
training checkpoints: every \num{20000}~steps up to step \num{200000},
then every \num{100000}~steps up to step \num{2000000}.\footnote{Released
at \url{https://github.com/NazaninShafiabadi/antisurprisal}. %
} Because the released file provides only
each word's mean over its contexts, we follow the released code to extract $p_t(w \mid c)$ at every checkpoint~$t$ for every context~$c$
of a word~$w$, where $c$ is a pair of consecutive sentences that contains $w$ and is at least
\ResMinContextLen~tokens long. The testbed takes the contexts of a word,
like the word bank itself, from the WikiText-103 test split
\citep{merity-etal-2016-pointer} and keeps the first \ResPubMaxContexts{}
in corpus order; we take them from the test and validation splits
together and keep the first \ResMaxContexts. We perform this extraction for a frequency-stratified sample of \ResIccNWords~words
(\ResIccNContexts~contexts; Section~\ref{sec:reliability}) and for the
words re-drawn in Section~\ref{sec:draws}, with a fixed
seed for each draw.

\section{Between-Word Reliability of Surprisal Summaries}
\label{sec:reliability}

\subsection{Sample}
This section measures the impact of the first difficulty: how much of the
variation of a word-level summary is due to the word itself, and how much
to the particular contexts in which it happened to be measured. The
testbed's word bank, built following \citet{chang-bergen-2022-word},
comprises the single-token word types of the WikiText-103 test split, excluding those tagged only as proper nouns. As it includes every such type, its words inherit the Zipfian distribution of the corpus, and most of them have few contexts (Section~\ref{sec:intro}). A sample drawn uniformly from it would
be dominated by such words and could not show how reliability changes
with the number of contexts. We instead stratify \emph{our evaluation
sample} (not the word bank itself) by the number of occurrences of each
word in that split, in three bands that give few-context and
many-context words comparable weight (Appendix~\ref{app:icc}).

\subsection{Reliability model}
For every context~$c$ of every word~$w$ in this sample, we compute
two summaries (slope and final level; see Section~\ref{sec:setup}) on the
surprisal curve of that context alone. Letting $y_{w,c}$ denote either summary, we
fit a one-way
random-effects model $y_{w,c} = \mu + \alpha_w + \varepsilon_{w,c}$, where the
word effects $\alpha_w$ have variance $\sigma^2_\alpha$ and the context effects
$\varepsilon_{w,c}$ have variance $\sigma^2_\varepsilon$
(Appendix~\ref{app:icc}). We then report the intraclass correlation
\citep{shrout-fleiss-1979-intraclass},
$\mathrm{ICC} = \sigma^2_\alpha / (\sigma^2_\alpha + \sigma^2_\varepsilon)$, which quantifies the share of variance in a single-context summary attributable to the
word itself. An $\mathrm{ICC}$ of \num{1} means that every context of a word yields the same summary, so that one context is enough; \num{0} means that the summary
reflects only the specific context sampled.

\subsection{Results}
The ICC is \ResIccSPosSlope{} for slopes and \ResIccSPosFinal{} for final levels on the frequency-stratified sample, and remains low in every frequency band, for words with few contexts as for words with many (Appendix~\ref{app:icc}): most of the variation in a single-context summary is due to the context rather than to the word. The implication for a word-level label depends on the number of contexts, $k$, over which it is averaged. Following the Spearman-Brown formula
\citep{spearman-1910-correlation,brown-1910-some}, the reliability of a mean over $k$
contexts is $k\rho / (1 + (k-1)\rho)$, where $\rho$ is the single-context
ICC.

Assuming, by extrapolation from the sample, that the single-context ICC carries over to the entire word bank, we apply this formula to each word based on its own number of contexts. For the median word, with \ResRelMedianN~contexts, this gives a reliability of \ResRelSlopeMedian{} for the slope and \ResRelFinalMedian{} for the final level (less once the dependence between the contexts of a word is taken into
account; Appendix~\ref{app:icc}), and \ResRelSlopeBelowHalf\% and \ResRelFinalBelowHalf\% of words respectively fall below \num{0.5}. For the \ResFloorShareNOne\% of words with a single context, the reliability of the slope is \ResIccSPosSlope: it mostly reflects the context sampled rather than the word. For word-level labels, the remedy is to increase the number of contexts per word rather than
the number of words, and the reliability of the specific word means being compared
should be reported rather than assumed from the overall size of
the corpus.

A mean computed over whatever contexts the corpus offers thus depends, for most
words, on which contexts were drawn, even when aggregate statistics over
many words do not.   Such a mean cannot be read word by word, and its correlation with any property of the word, such as the age at which children learn it, is attenuated by the square root of its reliability: a weak or null correlation may reflect the measurement rather than the absence of a relation.

\subsection{External replication}
We reconstruct the between-word ICC of the final level from the per-word summary statistics released by \citet{ficarra-etal-2025-distributional} and \citet{chang-bergen-2022-word} (Appendix~\ref{app:replication}). Because neither study releases per-context values, the final level is the only summary their data allow. The reconstructed ICC is \ResFicarraIccCtxFinalRange{} for the GPT-2 model trained on three corpora in the first study, and \ResChangBergenIccCtxFinalRange{} across the four architectures in the second (\ResChangBergenIccCtxFinalBERT{} for BERT, the closest to the testbed's model), against \ResIccSPosFinal{} in the testbed. In every dataset, whatever its model, corpus and word bank, the word itself accounts for at most two fifths of the variance of a single-context final surprisal, so this low reliability is not a by-product of the testbed. Because both studies average a hundred or more contexts per word, the Spearman-Brown formula puts the reliability of their published means at \ResFicarraRelMin{} or higher. The difficulty thus lies, for final levels at least, with words measured in few contexts, which dominate exhaustive word banks such as the testbed's, not with means over many contexts.

\section{Word-Specific and Context-Specific Terms of Surprisal}
\label{sec:terms}

\subsection{Estimating the word-specific term}
By the identity of Section~\ref{sec:setup}, the surprisal $S$ of a word
in each of its contexts is the word-specific term
$W_t(w) = -\log_2 p_t(w)$ minus a context-specific term,
$\mathrm{PMI}_t(w, c)$, and so is its mean over the contexts sampled for $w$,
  with the PMI term averaged over them. $W$ is not observed, so we estimate it in three ways (details and limits
discussed in Appendix~\ref{app:wordterm}): as the negative log of the mean
probability the model assigns to $w$ at the masked positions of the corpus,
either leaving out the sentence pairs that contain $w$ (the off-context
estimate) or not (the inclusive estimate); and, as a check, from an empty context (the
empty-context estimate). For each word, we then compare the slope and the final
level of its mean surprisal with those of $W$.

\subsection{The surprisal trend hardly tracks the word-specific term}
On the \ResNWords~words of the testbed's word bank, the
slope of $W$ correlates with the slope of $S$ at only
$r = \ResWvcCorrSPosW$ (\num{95}\% interval \ResWvcCorrSPosWCI) under the
off-context estimate and at $r = \ResWvcCorrSPosWFull$
(\ResWvcCorrSPosWFullCI) under the inclusive one, two values biased in opposite directions, the first because the exclusion
removes the positions where $w$ is masked, the second because it shares
them, and their noise, with $S$ (Appendix~\ref{app:offctx}); across word sets and
estimates of $W$, the correlation lies between \ResWvcCorrSPosWMin{} and
\ResWvcCorrSPosWMax{} (Table~\ref{tab:wvc}).\footnote{The slope of $S$ also
correlates with that of the PMI term, but this correlation is high by
construction.} The low reliability of slopes (Section~\ref{sec:reliability}) attenuates any
correlation. On the \ResIccNWords-word sample, whose words have more
contexts, correcting for it gives \ResWvcDisattOff{} under the off-context
estimate and \ResWvcDisattEmpty{} under the empty-context one, with
intervals reaching \ResWvcDisattValidUpper{} (Appendix~\ref{app:wvcslopes});
the correction does not apply to the inclusive estimate, which shares its
errors with $S$.

Under every estimate of $W$, then, which words see their surprisal fall
faster than others reflects mostly how much the contexts sampled for it
come to help predict it (the PMI term), and little how fast the model comes
to expect each word irrespective of context ($W$). Under the two
corpus-based estimates, the PMI term separates words hardly better than the
surprisal itself: on the \ResIccNWords-word sample, the ICC of its slope is
\ResWvcIccPmiPosSlope{} (\ResWvcIccPmiFullSlope{} under the inclusive
estimate), against \ResIccSPosSlope{} for $S$. It is much higher under the
empty-context estimate (\ResWvcIccPmiPosSlopeB), but any error in the estimate of $W$ passes into
the PMI term as a word-level component that raises its ICC, and that
estimate is the most exposed to such errors (Appendix~\ref{app:pmiword}).

\subsection{The final level carries more of the word}
Final levels behave differently. The final level of $W$ correlates with that of $S$ at
\ResWvcCorrFinalSPosW{} under the off-context estimate and
\ResWvcCorrFinalSPosWFull{} under the inclusive one
(\ResWvcCorrFinalSPosWSample{} and \ResWvcCorrFinalSPosWFullSample{} on
the \ResIccNWords-word sample; less under the empty-context estimate), and
removing $W$ lowers the ICC of the final level from \ResIccSPosFinal{} to
\ResWvcIccPmiPosFinal{} under either corpus-based estimate. The word-specific
term thus contributes moderately to the final level of surprisal, and
hardly to its slope.

\section{The Dual-Metric Framework}
\label{sec:rotation}

What Sections~\ref{sec:reliability} and~\ref{sec:terms} show holds for
any word-level label read off surprisal trajectories, but it has
particular consequences for the testbed, whose labels contrast two
surprisals of the same word. As \citet{shafiabadi-wisniewski-2025-beyond} argue, knowing a word is not only knowing where it
fits but also where it does not, which a surprisal curve that only measures the former cannot show. They make the second half measurable by
pairing the surprisal $S$ of the previous sections (written \Spos{} from
now on and measured in a positive context~$c^{+}$ where $w$ is masked)
with an anti-surprisal \Sneg{}: the surprisal of $w$ at the mask of a
negative context~$c^{-}$ (the same context with another randomly chosen
word masked instead). A rising \Sneg{} is read as the model learning to
reject $w$ where it does not fit. Each word is labelled by the signs of the
least-squares slopes of its two mean trajectories: the majority category,
a falling surprisal with a rising anti-surprisal (\ResPubDownUp\% of
the \ResNWords~words in the testbed's published table), is what ordinary lexical
learning predicts, and the three minority categories (\ResFloorPooledMinority\%) are
read as distinct acquisition profiles. We now examine what the
decomposition of surprisal and the low reliability of its summaries imply
for such a contrast.

\subsection{The contrast cancels the word-specific term}
By the identity of Section~\ref{sec:setup}, \Spos{} and \Sneg{} share the
word-specific term exactly. Their difference,
$d = \Spos - \Sneg = \mathrm{PMI}(w, c^{-}) - \mathrm{PMI}(w, c^{+})$,
therefore contains only PMI terms, with no context-independent term, and
their mean,
$m = \tfrac{1}{2}(\Spos + \Sneg)$, keeps the word-specific term along with
the average of the two PMI terms. As for $S$, we summarise $m$ and $d$ by their slopes, which
determine those of \Spos{} and \Sneg{}, hence the categories
(Appendix~\ref{app:rotation}, which also gives final levels).

\subsection{Two tightly linked metrics}
Beyond their shared word-specific term, \Spos{} and \Sneg{} differ by a
trend that is the same for almost every word: the slope of $d$ is negative
for \ResRotationDShare\% of words, so that a fitting context comes to
help the model more than an unfitting one as training proceeds (a reading
qualified below), and how much more it helps separates words no better than \Spos{} does (the ICC of the slope of
$d$ is \ResIccDSlope; Appendix~\ref{app:rotation}). The anti-surprisal thus
follows the surprisal, offset by a near-universal trend, and adds little
that is specific to the word. For these words,
the category reduces to a single comparison: a word leaves the majority category when the slope
of $m$ departs from zero by more than half that of $d$
(Appendix~\ref{app:rotation}). The measured slope of $m$, like that of $S$, follows
the word-specific term only weakly ($r = \ResWvcCorrMW$, \num{95}\% interval
\ResWvcCorrMWCI, under the off-context estimate and \ResWvcCorrMWFull{}
under the inclusive one; Table~\ref{tab:wvc} and Appendix~\ref{app:category}), so the categories are decided by
context-specific terms, which separate words poorly.

\subsection{The negative context still shows the word}
\label{sec:negctx}
The framework also raises a problem of its own. The reading of $d$ above assumes that
$\mathrm{PMI}(w, c^{-})$ reflects the model's assessment of $w$ in an
unfitting context. But, as defined above, the negative context is the
positive one with another word masked, so that $w$ itself remains visible
in every negative context (\ResConfoundNegativeRate\%), whereas it is
visible in a positive one only when it occurs there twice
(\ResConfoundPositiveLeakRate\%). For $w$ = \textit{cat} in \textit{the cat sat on the mat by the door}, the
positive context is \textit{the \texttt{[MASK]} sat on the mat by the door}
and a negative one \textit{the cat sat on the mat by the
\texttt{[MASK]}}, in which \textit{cat} is scored at the mask while it
remains in plain view. A rise in anti-surprisal may thus reflect learning
not to repeat a visible token rather than learning to reject the word, and
since the two leak rates differ, this confound does not cancel in $d$
(Appendix~\ref{app:confound}).

\section{Item-Level Reproducibility}
\label{sec:mechanism}

The analyses so far bear on continuous summaries, whereas the testbed
publishes lists of words for each category. If these categories are
decided by context-specific terms
(Sections~\ref{sec:reliability} to~\ref{sec:rotation}), as the concentration of minority categories among words measured in few
contexts also suggests (Appendix~\ref{app:minority}), a word's category
should change when the procedure is run again, even if
the share of each category does not: whether it does is a check of
item-level reproducibility.

\subsection{Mechanism}
The masked position of a positive context is nearly always
forced, $w$ usually occurring once in it, whereas that of a negative
context is drawn at random among its other words
(Appendix~\ref{app:confound}). Two runs of the released code, which sets no seed, therefore share their
positive contexts but not their negative ones: \Sneg{}, and with it the
category, depends on a random draw. This is one source of instability, not
necessarily the only one. Because the draw is made once and reused at
every checkpoint, each trajectory is consistent across checkpoints and a
single run cannot reveal it.

\subsection{Three draws}
\label{sec:draws}
To measure this instability, we drew the negative positions twice more,
with fixed seeds and the positive contexts held fixed (those stored in the
testbed's repository, from yet another run of its code), which gives, with
the draw stored there, three independent draws over the
\ResRedrawsNWords~words of the word bank. Across draws, which share their
positive masks, the surprisal of a word is identical by construction and
its anti-surprisal slopes hardly agree ($r = \ResDrawsCorrSNegRange$). The
share of words whose anti-surprisal decreases, the feature common to two of
the three minority categories, is stable (\ResRedrawsRateRange\% per draw),
but its members are not: of the words in the group in one draw, only
\ResRedrawsOverlapShareRange\% are in it in another. As the draws share the
contexts of each word, and hence their number, which strongly affects the
chance of falling into the group (Appendix~\ref{app:minority}), chance must be
computed within bands of that number: the overlap is then
\ResRedrawsOverlapRatioNRange~times what chance predicts, and
\ResRedrawsAllThreeObserved{} words fall into the group in all three draws,
where \ResDrawsAllThreeExpectedN{} are expected
($\chi^2_{\ResDrawsChiSqNdf} = \ResDrawsChiSqN$).
Read as a beta-binomial within bands, this over-dispersion corresponds to
an intraclass correlation of $\rho \approx \ResDrawsRhoN$: membership has a
weak component that persists across draws, which may come from the word or
from the contexts it is measured in, both fixed here, superimposed on a
much larger component attributable to the draw. A per-word label should
therefore not be read as evidence of a word-specific trajectory.

\section{Discussion}
\label{sec:discussion}

Our claims differ in strength. That the testbed's per-word categories change with the draw of mask
positions is shown directly (Section~\ref{sec:mechanism}), and so is the dependence
of its published minority categories on words measured in few contexts
(Appendix~\ref{app:minority}), and the low between-word reliability of
surprisal summaries is measured in the testbed and, for final levels, in
two other studies (Section~\ref{sec:reliability}). The claim that the trend of a word's surprisal, and the categories built
from two surprisals, follow the context-specific term
(Sections~\ref{sec:terms} and~\ref{sec:rotation}) is the one most sensitive to how
the word-specific term is estimated. The corpus-based and empty-context
estimates, biased in different ways (Appendix~\ref{app:wordterm}), agree only
weakly on its slope; under none of the three does the word-specific term
account for more than a small part of the measured trend, but only under the two
corpus-based estimates does the context-specific term separate words poorly.

These results call for three reporting practices.
\emph{(a)} Studies that compare words through a trajectory summary
\citep{chang-bergen-2022-word,chang-etal-2024-characterizing,portelance-etal-2023-predicting,evanson-etal-2023-language}
should report its between-word reliability, given the number of contexts
behind each mean, rather than assume it from the size of the corpus.
\emph{(b)} Studies that wish to separate what is learned about a word from
what is learned about its contexts can report the two terms of
Section~\ref{sec:setup} separately, stating and varying the baseline used
for $p_t(w)$ and, when it is estimated from a corpus, whether the contexts
of $w$ are left out. \emph{(c)} Methods that draw contexts or positions at
random should fix and store the draw, and check that per-word labels
survive independent draws before publishing them: the stability of the share of
each category does not imply that of its members. We have not audited the other studies
cited: they are exposed to the risk behind (a), not shown to be affected
by it; the published final levels of \citet{chang-bergen-2022-word} are
in fact reliable (Section~\ref{sec:reliability}), while their ages of
acquisition remain untested.

For the testbed, the intuition that knowing a word includes knowing where
it does not fit is untouched, and so is the aggregate result that most
words see their surprisal fall and their anti-surprisal rise, although a
rising anti-surprisal may reflect learning not to repeat a visible token
rather than learning to reject the word (Section~\ref{sec:negctx}). The
reading of the categories as four acquisition profiles, however, does not
hold: they largely record the contexts and mask positions sampled for
each word. The argument is not specific to
surprisal. Any word-level measure computed in sampled contexts describes a
word only insofar as it varies more between words than across the contexts
of a word, and a label built from the signs of the trends of two such
measures carries no more information about the word than the summaries it
thresholds.

\begin{acknowledgments}
This work has benefited from the support of the ``France 2030''
investment plan, under the IdEx programme of Université Paris Cité
(ANR-18-IDEX-0001), within which the inIdEx project EFL is carried out. It was also partially
funded by the DiagnoSTIC project, supported by the Agence de l'Innovation de
Défense (grant no.~2022-65-0079), and by the DeepTypo project, supported by
the Agence Nationale de la Recherche (grant no.~ANR-23-CE38-0003).
Generative AI tools were used to assist with drafting the text and
writing the code. All ideas and analyses are the authors' own. All output
was carefully checked, and the authors take full responsibility for the
content of this article.
\end{acknowledgments}

\clearpage
\appendix
\appendixsection{The Reliability Model}
\label{app:icc}

This appendix details the reliability analysis of
Section~\ref{sec:reliability}: how the evaluation sample is drawn, the
model fitted to it, how the intraclass correlation and the reliability of
a mean over several contexts follow from that model, and how it is
estimated.
Throughout, $w$ indexes the words of the sample and $c$ the contexts of a
word; $y_{w,c}$ is either summary of Section~\ref{sec:setup}, the slope
or the final level, computed on the surprisal curve of $w$ in context $c$
alone; $n_w$ is the number of contexts of $w$, $N_W$ the number of words
and $N = \sum_w n_w$ the total number of contexts.

\subsection{Sample}
The three bands of Section~\ref{sec:reliability} hold the words with
\num{5}--\num{15}, \num{16}--\num{50}, and \num{51} or more occurrences in the test portion of
WikiText-103; we draw \ResIccBandWordsLow~words from each band, with \ResIccBandCtxLow{},
\ResIccBandCtxMid{} and \ResIccBandCtxHigh~contexts
respectively.\footnote{The sample was drawn before proper nouns were
removed from the word bank, so that \ResIccNOutsideBank{} of its words are
not in it; the analysis does not use the published labels.} Since
contexts are drawn from the test and validation splits together, the
count of occurrences tracks the number of contexts without bounding it.

\subsection{Model}
We model each summary as
\begin{equation*}
  y_{w,c} = \mu + \alpha_w + \varepsilon_{w,c},
\end{equation*}
where $\mu$ is the grand mean of $y_{w,c}$ over every word and context of
the sample, $\alpha_w$ the deviation attributable to word $w$ and
$\varepsilon_{w,c}$ the deviation attributable to context $c$,
independent, mean-zero random variables of variance $\sigma^2_\alpha$ and
$\sigma^2_\varepsilon$. The model is not a deterministic equality but a
decomposition of variance into a between-word and a within-word
component. This one-way random-effects model is the classical way of
separating, in repeated measurements of the same units, the variance due
to the units from that due to the occasions of measurement
\citep{shrout-fleiss-1979-intraclass,mcgraw-wong-1996-forming}: here,
the units are words and the occasions their contexts. We fit it
separately for the slope and for the final level, estimating the two
variance components with the classical ANOVA mean-squares estimator,
corrected for the sample's unequal numbers of contexts per word
\citep{searle-etal-1992-variance}, given below.

\subsection{Intraclass correlation}
The intraclass correlation
\begin{equation*}
  \mathrm{ICC} = \frac{\sigma^2_\alpha}{\sigma^2_\alpha + \sigma^2_\varepsilon}
\end{equation*}
is the share of the variance of a single-context summary that is due to
the word. It is the relevant notion of reliability here because the
testbed's own summary is an average of $y_{w,c}$ over the contexts sampled
for $w$: if $\sigma^2_\alpha$ is small relative to $\sigma^2_\varepsilon$,
that average is driven mostly by which contexts happened to be sampled,
not by the word. Averaging $k$ independent contexts divides the context
variance by $k$ and leaves the word variance unchanged, so that the
reliability of a $k$-context mean is
$\sigma^2_\alpha / (\sigma^2_\alpha + \sigma^2_\varepsilon / k)$, which
rearranges to the Spearman-Brown formula used in
Section~\ref{sec:reliability}.

\subsection{Estimation}
With word means $\bar{y}_w = \tfrac{1}{n_w} \sum_c y_{w,c}$ and grand mean
$\bar{y} = \tfrac{1}{N} \sum_w n_w \bar{y}_w$, the between-word and
within-word mean squares are
\begin{equation*}
  \mathrm{MS}_B = \frac{1}{N_W - 1} \sum_w n_w \,(\bar{y}_w - \bar{y})^2,
  \qquad
  \mathrm{MS}_W = \frac{1}{N - N_W} \sum_w \sum_c (y_{w,c} - \bar{y}_w)^2,
\end{equation*}
and, with $n_0 = \bigl(N - \sum_w n_w^2 / N\bigr) / (N_W - 1)$ the
effective number of contexts per word, the variance components and the ICC
of a single context are estimated by
\begin{gather*}
  \hat{\sigma}^2_\varepsilon = \mathrm{MS}_W,
  \qquad
  \hat{\sigma}^2_\alpha = \frac{\mathrm{MS}_B - \mathrm{MS}_W}{n_0},
  \\
  \mathrm{ICC} = \frac{\hat{\sigma}^2_\alpha}
                      {\hat{\sigma}^2_\alpha + \hat{\sigma}^2_\varepsilon}
  = \frac{\mathrm{MS}_B - \mathrm{MS}_W}
         {\mathrm{MS}_B + (n_0 - 1)\, \mathrm{MS}_W}.
\end{gather*}
On the sample, $N_W = \ResIccNWords$, $N = \ResIccNContexts$, $n_w$ ranges
from \ResIccNwMin{} to \ResIccNwMax{} (median \ResIccNwMedian) and
$n_0 = \ResIccNZero$. The word component is clearly detected for both
summaries: $F = \ResIccSPosSlopeF$ for slopes and \ResIccSPosFinalF{} for
final levels, on \ResIccDfBetween{} and \ResIccDfWithin~degrees of
freedom ($p = \ResIccSPosSlopeP$ and $\ResIccSPosFinalP$). It is also
precisely estimated: \num{95}\% intervals from a bootstrap over words (\num{2000}~resamples, fixed seed) are \ResIccSPosSlopeCI{} for the ICC of slopes and
\ResIccSPosFinalCI{} for that of final levels, close to the exact
intervals derived from the $F$ distribution (\ResIccSPosSlopeCIF{} and
\ResIccSPosFinalCIF). Within each frequency band, from the least to the
most frequent, the ICC is \ResIccSPosSlopeBandLow, \ResIccSPosSlopeBandMid{}
and \ResIccSPosSlopeBandHigh{} for slopes and \ResIccSPosFinalBandLow,
\ResIccSPosFinalBandMid{} and \ResIccSPosFinalBandHigh{} for final levels,
the word component remaining significant in every band. The ICC is thus
low in every band, for slopes as for final levels, so that the conclusion
of Section~\ref{sec:reliability} does not depend on the
stratification.
The model treats the contexts of a word as independent, which they are not:
kept in corpus order, those of a frequent word often come from a few
articles (\ResCtxSameArticleShare\% of the pairs of contexts of a word share
an article on this sample). Adding an article level to the model lowers the
word-level ICC to \ResIccSlopeArticle{} for slopes and \ResIccFinalArticle{}
for final levels, and the reliability of a mean over several contexts,
estimated by resampling whole articles, falls below the Spearman-Brown
prediction (\ResSBEmpiricalExample), so that the values of
Section~\ref{sec:reliability} are, if anything, too high.

\appendixsection{Reconstructing Between-Word ICC from Published Summary
Statistics}
\label{app:replication}

\citet{ficarra-etal-2025-distributional} train a \num{12}-layer GPT-2 from
scratch with \ResFicarraNSeeds~seeds on each of three corpora, averaging
each word's surprisal over \ResFicarraNContextsPerWord{} positive contexts
per checkpoint; \citet{chang-bergen-2022-word} train four architectures
with a single seed. Their unidirectional models (LSTM and GPT-2) predict
a word from its left context and their bidirectional ones (BiLSTM and
BERT) at a masked position, which also changes the set of eligible
contexts, so we report their ICCs (\ResChangBergenIccCtxFinalLSTM,
\ResChangBergenIccCtxFinalGPT, \ResChangBergenIccCtxFinalBiLSTM{} and
\ResChangBergenIccCtxFinalBERT{} respectively) without comparing them.
Both studies first fix a word bank derived from the MacArthur--Bates
Communicative Development Inventories (CDI; \citealp{fenson-etal-2007-macarthur}), lists of words that children
learn early, and then extract each word's contexts from an evaluation
corpus. Both release, for the final surprisal of each word $w$, the number $n_w$ of contexts it is averaged over and the mean
$\bar{y}_w$ of the per-context values $y_{w,c}$, but not these values
themselves; the second study also releases their standard deviation
$s_w$, and the first study the bootstrap standard error $e_w$ of the mean, which we convert
into a standard deviation by $s_w = n_w e_w / \sqrt{n_w - 1}$, the
relation that holds for the ideal bootstrap. These three quantities are
all that the estimator of Appendix~\ref{app:icc} requires: $n_0$, the
grand mean and $\mathrm{MS}_B$ depend on the data only through $n_w$ and
$\bar{y}_w$, and the within-word sum of squares of each word is
$\sum_c (y_{w,c} - \bar{y}_w)^2 = (n_w - 1)\, s_w^2$, so that
\begin{equation*}
  \mathrm{MS}_W = \frac{1}{N - N_W} \sum_w (n_w - 1)\, s_w^2.
\end{equation*}
The ICC computed from the published summaries is thus exactly the one
their per-context values would give. The reliability of each published mean then follows by the
Spearman-Brown formula with $k = n_w$. For the first study, the ICC is
computed separately for each of its three training seeds and averaged.
Both replications are limited in two ways: they cover only the final
level, not the slope, since a slope-based ICC would require each study's
per-context values across checkpoints, which neither releases; and both
are confined to words well-attested enough to appear in a CDI-derived
word bank in the first place, with a hundred or more contexts each.

\appendixsection{Estimating the Word-Specific Term}
\label{app:wordterm}

\subsection{Why the term must be estimated}
Section~\ref{sec:terms} splits the surprisal of a word into a
word-specific term, $W_t(w) = -\log_2 p_t(w)$, and a context-specific one,
and asks which of the two the differences between words follow. This
requires a value for $p_t(w)$, the probability that the model gives $w$
irrespective of context, and that value is not immediate. A language model
only ever predicts a word in some context: a masked model such as that of the
testbed outputs $p_t(w \mid c)$ at a masked position of an input, and no
input is free of context. The identity of Section~\ref{sec:setup}
holds for any baseline that does not depend on the context, so $p_t(w)$
has to be defined, and the definition decides how surprisal is split. The
natural choice is the marginal probability of $w$, its conditional
probability averaged over the contexts of the corpus, which can only be
estimated. We therefore use three estimates that rest on different
assumptions, and the main text states under which of them each claim
holds.

\subsection{Off-context and inclusive estimates}\label{app:offctx}
The off-context estimate approximates the marginal, with one departure: it
is the negative log of the mean probability the model gives $w$ at a masked
position, averaged over all \ResWvcNPositions~positions of the test and
validation sentence pairs of WikiText-103 (one word masked at a time, as in
the framework, excluding special tokens and punctuation; $w$ itself is
eligible), leaving out, for each $w$, the sentence pairs that contain it.
Every context of $w$, positive or negative, comes from such a pair, so that
without the exclusion the estimate would share the occurrences of $w$, and
the noise of their scores, with \Spos{}, which biases the correlation
between the slopes of $W$ and \Spos{} upwards. We call the estimate
computed without the exclusion the inclusive estimate.

The exclusion has a cost of its own: it removes the positions where $w$ is
the masked word, towards which a model that learns where $w$ occurs moves
probability. If $a_t(w)$ is the share of the probability the model gives
$w$, summed over all positions, that falls in the excluded pairs, the
off-context estimate exceeds the inclusive one by $-\log_2(1 - a_t(w))$, up
to a term that is constant across checkpoints and so does not affect
slopes. Most of the excluded probability, a median of
\ResWvcOwnShareMedianFinal\% at the last checkpoint, lies at the
positions where $w$ itself is masked rather than at those where it
remains visible. This excess rises as the model learns to predict $w$ where it
occurs, which goes with a falling \Spos{}, so it biases the same
correlation downwards. It is substantial: its slope accounts for
\ResWvcBiasSlopeVarShare\% of the variance of the slope of $W$, with a
median of \ResWvcBiasMedianFinal~bits at the last checkpoint. As the two
corpus-based estimates err in opposite directions, we report both
(Table~\ref{tab:wvc}); the empty-context estimate is exposed to neither
bias. The exclusion barely changes the ICC of the PMI term
(\ResWvcIccPmiFullSlope{} for slopes and \ResWvcIccPmiFullFinal{} for final
levels under the inclusive estimate, against \ResWvcIccPmiPosSlope{} and
\ResWvcIccPmiPosFinal{} under the off-context one), so that its low
reliability does not depend on it. Both estimates are stable: on the word bank, their slopes
have split-half correlations of \ResWvcSplitHalf{} and
\ResWvcSplitHalfFull{} between two halves of the positions.

\subsection{Empty-context estimate}
\label{app:emptyctx}
The empty-context estimate is the probability of $w$ at the mask of the
input \texttt{[CLS] [MASK] [SEP]}, the closest a masked model comes to an
input without context. It uses no corpus sentence, but it is not free of context: the masked
position both opens and closes a one-word sequence, an input the model
rarely if ever sees in training, so that the estimate favours words that
can begin a sentence or stand alone, and increasingly so as the model
learns where words occur. This preference differs between words but not
between the contexts of a word, so it is an error of the kind discussed in
Appendix~\ref{app:pmiword}. Moreover, the framework floors the probabilities
behind \Spos{} and \Sneg{} at a smoothing constant of $10^{-9}$, which caps
them at \num{29.9}~bits, a value that this estimate of $W$ can exceed, so that
its PMI terms then mix a censored and an uncensored quantity.

\subsection{Slopes and agreement between the estimates}
\label{app:wvcslopes}
With $W$ estimated in any of the three ways, each term can be followed across
training through its slope. Slopes are least-squares slopes against the
checkpoint index, as elsewhere; since a slope is linear in the series it
is fitted to, the identities of Appendix~\ref{app:rotation} extend to $W$, with $m = \tfrac{1}{2}(\Spos + \Sneg)$ and
  $d = \Spos - \Sneg$ the mean and difference of Section~\ref{sec:rotation},
and hold to numerical precision. Writing $\mathrm{PMI}^{\pm}$ for
$\mathrm{PMI}(w, c^{\pm})$:
\begin{gather*}
  \operatorname{slope}(\Spos) = \operatorname{slope}(W) -
  \operatorname{slope}(\mathrm{PMI}^{+}),\\
  \operatorname{slope}(m) = \operatorname{slope}(W) - \tfrac{1}{2}
  \bigl(\operatorname{slope}(\mathrm{PMI}^{+}) +
  \operatorname{slope}(\mathrm{PMI}^{-})\bigr),\\
  \operatorname{slope}(d) = \operatorname{slope}(\mathrm{PMI}^{-}) -
  \operatorname{slope}(\mathrm{PMI}^{+}).
\end{gather*}
Table~\ref{tab:wvc} correlates the slope of $W$ with those of \Spos{} and
of $m$ under each of the three estimates, with percentile intervals from a
bootstrap over words (\num{2000}~resamples, fixed seed).
Across words, the slope of $W$ predicts at most \ResWvcRsqMax\% of the
variance of the slope of \Spos{}. Under the two corpus-based estimates, it
also varies much less than that slope (variance ratio
\ResWvcVarRatioCorpusBank{} on the word bank, at most
\ResWvcVarRatioCorpusSampleMax{} on the \ResIccNWords-word sample). Under
the empty-context estimate, it varies more (\ResWvcVarRatioEmptyBank), but
its variations reappear, reversed, in the PMI term
($r = \ResWvcCorrWPmiEmptyBank$) and leave \Spos{} unchanged, as the error
discussed in Appendix~\ref{app:pmiword} would. The estimates can also
be compared with each other: the slopes of $W$ under the empty-context
estimate correlate at only \ResWvcBaselineAgree{} with those under the
off-context one and \ResWvcBaselineAgreeFull{} with those under the
inclusive one (the two corpus-based estimates at \ResWvcCorpusAgree), so
that no estimate is a reference, which is why the main text claims only
that the word-specific term accounts for little of the slope of \Spos{} or
of $m$, a claim that holds under all three (Table~\ref{tab:wvc}). The low reliability of slopes attenuates these correlations. On the
\ResIccNWords-word sample, we divide each by the square root of the product
of the reliabilities of the two slopes, computed on the same words:
\ResWvcRelSPos{} for \Spos{} (split-half over contexts, with the contexts of an article kept in the same half) and
\ResWvcRelWOff{} for $W$ under the off-context estimate (split-half over
positions), both stepped up by the Spearman-Brown formula, and 1 under the
empty-context estimate, where $W$ is deterministic. This gives
\ResWvcDisattOff{} \ResWvcDisattOffCI{} and \ResWvcDisattEmpty{}
\ResWvcDisattEmptyCI{} respectively; the intervals hold the reliabilities
fixed and so understate the uncertainty. The correction assumes that the
errors of the two slopes are independent, which the exclusion ensures for
the off-context estimate and which holds trivially for the empty-context
one, but which fails for the inclusive estimate: its errors are partly
those of \Spos{} (Appendix~\ref{app:offctx}), so that the correction would
amplify the shared error along with the signal (it would give
\ResWvcDisattFull{} \ResWvcDisattFullCI).

\subsection{Does the PMI term describe the word?}
\label{app:pmiword}
That the word-specific term accounts for little of the trend leaves open
whether the PMI term, which does account for it, describes the word. Calling it
context-specific means only that it varies with the context:
$\mathrm{PMI}_t(w, c)$ depends on the word as well, so that a trend
following it could still describe the word. Whether it does is decided
not by the decomposition but by its between-word reliability. Under the
two corpus-based estimates, this reliability is low, with an ICC of
\ResWvcIccPmiPosSlope{} for slopes and \ResWvcIccPmiPosFinal{} for final
levels under the off-context one (\ResWvcIccPmiFullSlope{} and
\ResWvcIccPmiFullFinal{} under the inclusive one), which is what
Section~\ref{sec:terms} reports. Under the
empty-context estimate, it is high, \ResWvcIccPmiPosSlopeB{} and
\ResWvcIccPmiPosFinalB{} respectively. But any error in the estimate of
$W$ is constant across a word's contexts and passes, with its sign
reversed, into the PMI term as a word-level component, which raises its
ICC; the empty-context estimate, whose slopes agree with the corpus-based
ones at only \ResWvcBaselineAgree{} and \ResWvcBaselineAgreeFull{}, whose PMI terms mix censored and
uncensored quantities, and which favours words that can begin a sentence
(Appendix~\ref{app:emptyctx}), is the more exposed to such an error. This is why
the main text claims the low reliability of the PMI term only under the
corpus-based estimates (Section~\ref{sec:discussion}).

\begin{table}[t]
\centering\footnotesize
\setlength{\tabcolsep}{2.5pt}
\begin{tabular}{llcc}
\toprule
Word set & Estimate & Slope of $S$ & Slope of $m$ \\
\midrule
Word bank & Off-context & \ResWvcCellSPosRepoA & \ResWvcCellRepoA \\
  & Inclusive & \ResWvcCellSPosRepoFull & \ResWvcCellRepoFull \\
  & Empty-context & \ResWvcCellSPosRepoB & \ResWvcCellRepoB \\
\midrule
\ResIccNWords-word sample & Off-context & \ResWvcCellSPosSampA & \ResWvcCellSampA \\
  & Inclusive & \ResWvcCellSPosSampFull & \ResWvcCellSampFull \\
  & Empty-context & \ResWvcCellSPosSampB & \ResWvcCellSampB \\
\bottomrule
\end{tabular}
\caption{Correlation across words between the slope of the word-specific
term and the slope of $S$ (\Spos{} in Section~\ref{sec:rotation}) or of $m$, by word
set (the \ResNWords~words of the testbed's word bank and the
\ResIccNWords-word sample) and estimate of the word-specific term
(Appendices~\ref{app:offctx} and~\ref{app:emptyctx}), with 95\% bootstrap
intervals.}
\label{tab:wvc}
\end{table}

\appendixsection{The Change of Basis in Detail}
\label{app:rotation}

Section~\ref{sec:rotation} rewrites the two metrics of the testbed,
\Spos{} and \Sneg{}, in a different basis: their mean~$m$, which keeps
the word-specific term, and their difference~$d$, which cancels it. This
appendix answers three questions that the main text only summarises: how
the published categories, defined by the signs of the slopes of \Spos{}
and \Sneg, translate into conditions on the slopes of $m$ and $d$; how the
words, and the reliability of each metric, look in the new basis; and
whether a word's category survives when its own contexts are split in two.

\subsection{From the published categories to the $(m, d)$ basis}
We write a category as the signs of the slopes of \Spos{} (S) and \Sneg{}
(A), so that the majority category, a falling surprisal with a rising
anti-surprisal, is \DU. The basis $m = \tfrac{1}{2}(\Spos + \Sneg)$,
$d = \Spos - \Sneg$ turns the axes of the $(\Spos, \Sneg)$ plane by
\num{45}~degrees and rescales them. Since a least-squares slope is linear
in the series it is fitted to,
$\operatorname{slope}(\Spos) = \operatorname{slope}(m) +
\operatorname{slope}(d)/2$ and
$\operatorname{slope}(\Sneg) = \operatorname{slope}(m) -
\operatorname{slope}(d)/2$. These two equations translate directly into
the published categories, whatever the sign of
$\operatorname{slope}(d)$: a word is \DD{} exactly when
$\operatorname{slope}(m) < -|\operatorname{slope}(d)|/2$ and \UU{}
exactly when $\operatorname{slope}(m) > |\operatorname{slope}(d)|/2$;
otherwise $|\operatorname{slope}(m)| \le |\operatorname{slope}(d)|/2$,
and the word is \DU{} if $\operatorname{slope}(d) < 0$ and \UD{} if
$\operatorname{slope}(d) > 0$. As $\operatorname{slope}(d)$ is negative
for almost every word (Section~\ref{sec:rotation}), a word thus
leaves \DU{} when $\operatorname{slope}(m)$ departs from zero by more than
$|\operatorname{slope}(d)|/2$, the single comparison stated in the main
text.

\subsection{What decides the category}
\label{app:category}
The sign of $\operatorname{slope}(d)$ being near-constant, the category
depends on $\operatorname{slope}(m)$, whose sign splits the words close
to evenly: on the \ResNWords~words of the testbed's word bank, it is
positive for \ResRotationMUpShare\% of them and negative for
\ResRotationMDownShare\%. Whether $\operatorname{slope}(m)$, in turn,
follows the word-specific term is the question of
Section~\ref{sec:rotation}: the correlation between the slopes of
$m$ and of the word-specific term lies within \ResWvcCorrMWRange{} across
the six combinations of word set and estimate (Table~\ref{tab:wvc}), and
that between the slopes of \Sneg{} and of the word-specific term is
$r = \ResWvcCorrSNegW$ under the off-context estimate and
\ResWvcCorrSNegWFull{} under the inclusive one, so that anti-surprisal does not simply follow the
word-specific term either. Corrected for attenuation on the \ResIccNWords-word sample as in
Appendix~\ref{app:wvcslopes}, the correlation for $m$ is \ResDisattMOff{}
\ResDisattMOffCI{} under the off-context estimate and \ResDisattMEmpty{}
\ResDisattMEmptyCI{} under the empty-context one, the two estimates whose
errors are independent of those of $m$. The first is moderate, so that the word-specific term may account for a
real part of the reliable variation of the slope of $m$; but that variation
is a small share of the total (the ICC of the slope of $m$ is
\ResIccMSlope; Appendix~\ref{app:metricrel}), and the empty-context estimate does
not show it. The same holds for the words that leave the
majority category downwards: among \DD{} words, the context-specific part
of $m$ alone passes the bound $|\operatorname{slope}(d)|/2$ for
\ResWvcDDCtxShare\% of them under the off-context estimate
(\ResWvcDDCtxShareFull\% under the inclusive one), the word-specific term
alone for \ResWvcDDWShare\% (\ResWvcDDWShareFull\%).

\subsection{Reliability of the four metrics}\label{app:metricrel}
Changing the basis does not make the metrics more informative about the
word. On the \ResIccNWords-word sample of Section~\ref{sec:reliability},
the ICC of $d$ is \ResIccDSlope{} on slopes and \ResIccDFinal{} on final
levels, no higher than that of \Spos{} (\ResIccSPosSlope{} and
\ResIccSPosFinal), and the ICC lies within \ResPhaseZeroIccRange{} across
\Spos, \Sneg, $m$ and $d$ alike. For \Sneg{} as for \Spos{}, removing the word-specific term leaves the ICC
of slopes as low (\ResWvcIccPmiNegSlope{} under the off-context estimate
and \ResWvcIccPmiNegSlopeFull{} under the inclusive one, against
\ResWvcIccSNegSlope) and lowers that of final levels
(\ResWvcIccPmiNegFinal{} and \ResWvcIccPmiNegFinalFull, against
\ResWvcIccSNegFinal).

\subsection{Do two halves of a word's contexts agree on its category?}
The ICC measures the reliability of continuous summaries; its
counterpart for categories is the agreement between the labels that two
disjoint halves of a word's contexts assign to it, which should be high
if a category described the word rather than the sample of contexts drawn
for it. Unlike the draws of Section~\ref{sec:draws}, this check
keeps the draw fixed and splits the contexts. We compute the agreement for
the sign pattern, in the published basis (the signs of the slopes of
\Spos{} and \Sneg) and in the $(m, d)$ one (the signs of the slopes of $m$
and $d$), over \ResStabilityNSplits~random splits of the contexts of each
of the \ResStabilityNWords~words of the \ResIccNWords-word sample with at
least \ResStabilityMinContexts~contexts, using Scott's $\pi$
\citep{scott-1955-reliability} rather than raw agreement: $\pi$ is
\num{0} at chance agreement and \num{1} at perfect agreement, whereas raw
agreement is uninformative when one label is near-universal, since two
halves then agree without either telling us anything about the word. In
the published basis, raw agreement is \ResStabilityRawSA, which looks
near-perfect, but every word of this sample falls in the majority category, and so do
\ResHalfMajority\% of the labels its halves receive, so that agreement
costs nothing: $\pi = \ResStabilityPiSA$. In the $(m, d)$
basis, raw agreement is only \ResStabilityRawMD, yet
$\pi = \ResStabilityPiMD$: the sign of $d$ is the same for every word
here, so what between-word information the sample carries lies entirely
on $m$, and even there it is weak. This sample is not representative of the word bank as a
whole, so these values are not general estimates of either basis's
reliability; the point they make is general regardless: label agreement
must be chance-corrected before it is read as evidence of anything.

\subsection{Checkpoint index or training steps?}\label{app:axis}
Fitting slopes against the checkpoint index, as the testbed does, gives the
eleven checkpoints of the first 10\% of training as much weight as eleven
checkpoints covering half of it. Fitted against training steps instead, the
ICC of slopes on the \ResIccNWords-word sample is \ResAxisIccSlopeSteps{}
(against \ResIccSPosSlope), the correlations of Table~\ref{tab:wvc} range
from \ResAxisCorrMin{} to \ResAxisCorrMax, and the three draws of
Section~\ref{sec:draws} agree on the group of decreasing anti-surprisal
\ResAxisOverlapRatioNRange~times as often as chance within bands of $n$. Of
the published minority categories, \ResAxisMinorityKept\% survive the change
of axis.

\appendixsection{Negative Contexts and the Minority Categories}
\label{app:confound}

\subsection{Drawing of the mask positions}
The released code (\texttt{src/word\_evaluation.py} at commit
\texttt{0dcbb31} of the repository cited in Section~\ref{sec:setup})
draws both mask positions with Python's \texttt{random.choice}, the
positive one at line~\num{124} and the negative one at line~\num{134}, and never
sets a seed, so that each run draws different positions. The positive position is drawn
among the occurrences of $w$ in the context, the negative one among its
other words (punctuation, special tokens and copies of $w$ excluded), the
chosen word being replaced as a whole by a single mask token. Positions
are drawn once, when \texttt{main} builds the samples (line~\num{316}), and
reused at every checkpoint of the loop that follows (line~\num{333}).

\subsection{Negative-context confound}
The negative context is thus a copy of the positive one with another word
masked, and nothing removes $w$ itself from it. On all \ResConfoundNContexts~contexts of the
frequency-stratified sample, $w$ remains visible, unmasked, in
\ResConfoundNegativeRate\% of negative contexts. Conversely, because
only one occurrence of $w$ is masked in the positive condition, a second
unmasked copy of $w$ leaks into \ResConfoundPositiveLeakRate\% of positive
contexts.

Anti-surprisal is therefore measured with the answer partly written into
the input: a rise in anti-surprisal, which the framework reads as
learning to reject the word in an unfitting context, has an alternative
explanation, learning to avoid repeating a visible token, that this
material cannot rule out. And since the leak rates differ between the
two conditions (\ResConfoundNegativeRate\% versus
\ResConfoundPositiveLeakRate\%), the confound does not cancel in $d$:
only an equal, symmetric leak in both conditions would cancel in the
difference, by the same argument that removed the word-specific term in
Section~\ref{sec:rotation}.

\subsection{How the minority share depends on $n$}
\label{app:minority}
Are the minority categories, the three other than the majority one, noise
around slopes that are truly zero?
Estimating context noise from per-context slopes gives a within-word
correlation between the two slopes of $r = \ResHZeroRho$. Under a
true slope of exactly zero, the probability of each category is
$\tfrac14 \pm \arcsin(r)/2\pi$ regardless of the number of contexts
$n$ a word is averaged over: every category would hold \ResHZeroCellRange\%
of words. The published table is far from symmetric, so this literal
null is refuted, and the majority trend is real.

What survives is a dependence on $n$. Over the whole word bank, with each
word's number of contexts and category taken from the run behind the
published figures, the share of words in a minority category is
\ResMinShareNOne\% among words with a single context, \ResMinShareNTwoFour\%
among those with two to four, \ResMinShareNFivePlus\% among those with at
least five and \ResMinShareNFiftyPlus\% among those with at least fifty.
The published minority share (\ResFloorPooledMinority\%) thus rests almost
entirely on words measured in few contexts: \ResMinUnderFive\% of the
minority words have fewer than five.
Section~\ref{sec:draws} asks whether the labels of these words survive a new
draw.

\xhead*{Data and Code Availability}
The code needed to reproduce every number of this article is available
at \url{https://gitlab.huma-num.fr/gwisniewski/words-or-contexts}, and the per-context data it reads at
\url{https://doi.org/10.34847/nkl.6b91or58}.

\bibliographystyle{compling}
\bibliography{squib}

\end{document}